\documentclass[letterpaper, 10 pt, conference]{ieeeconf}  

\IEEEoverridecommandlockouts                              

\title{\LARGE \bf SG2Dex: Transferring Gripper VLAs to Dexterous Hands \\ via Selective Adaptation
}
\author{
Muhe Cai$^{1,2*}$,
Yi Wei$^{1,2*}$,
Xiaoqi Li$^{1,2*}$,
Kefei Zhu$^{1,2}$,
Yan Shen$^{1,2}$,\\
Chenrui Zhang$^{3}$,
Jiafeng Xu$^{1,2}$,
Ran Cheng$^{2}$,
Hao Dong$^{1,2}$
\thanks{*Equal contribution; $^{1}$CFCS, School of Computer Science, Peking University;$^{2}$PrimeBot;$^{3}$University of Warwick}
}

\usepackage{amsmath}
\usepackage{graphicx}
\usepackage{amssymb}
\usepackage{caption}
\usepackage{makecell}
\usepackage{array}
\usepackage{enumerate}
\usepackage{booktabs}
\usepackage{hyperref}
\usepackage{bm}
\usepackage{xcolor}
\usepackage[normalem]{ulem}
\usepackage{changes}
\usepackage{multirow}
\usepackage{arydshln}
\usepackage{adjustbox}

\definechangesauthor[
  color=red
]{rev}

\definecolor{xqcolor}{RGB}{38, 139, 210}
\definecolor{todo_color}{RGB}{255, 220, 0}
\definecolor{new_content_color}{RGB}{0, 100, 0}

\newcounter{mainresult}
\renewcommand{\themainresult}{\alph{mainresult}}

\begin{document}
\expandafter\let\csname endtabular*\endcsname\endtabular

\maketitle
\thispagestyle{empty}
\pagestyle{empty}

\begin{abstract}
Dexterous manipulation with multi-finger robotic hands remains challenging due to the scarcity of large-scale dexterous data compared with the abundant parallel-gripper demonstrations.
This data imbalance naturally motivates transferring knowledge from data-rich parallel-gripper policies to dexterous hands, yet we find that such cross-embodiment transfer is inherently asymmetric: arm motions are largely reusable across end-effectors, whereas dexterous hand control requires substantially greater embodiment-specific adaptation.
Moreover, replacing the end-effector alters the policy observations through changes in robot morphology, self-occlusion, and hand--object interaction patterns, requiring adaptation to these embodiment-specific cues while preserving broadly useful knowledge acquired during pretraining.
Based on this observation, we propose \textit{SG2Dex} (\underline{S}elective \underline{G}ripper-to-\underline{Dex}terous Transfer), a transfer-aware post-training framework for adapting pretrained parallel-gripper policies to dexterous manipulation. SG2Dex introduces Decoupled Action Modeling (DAM), which separates arm and hand action representations, allowing hand prediction to condition on transferable arm context while preventing newly adapted hand actions from influencing the arm. 
We further propose Selective Representation Distillation (SRD), which softly anchors selected multimodal representations to a frozen pretrained policy, balancing the preservation of reusable knowledge with the representation updates required for dexterous adaptation.
Experiments on two real-world robot embodiments across seven manipulation tasks show that SG2Dex consistently outperforms all evaluated baselines,
with particularly strong gains on tasks requiring multi-stage execution.
The code, dataset, and additional information are available on our project page: \url{https://sg2dex.caicai0052.workers.dev}.
\end{abstract}

\begin{figure}[!t]
    \centering
    \includegraphics[width=\linewidth]{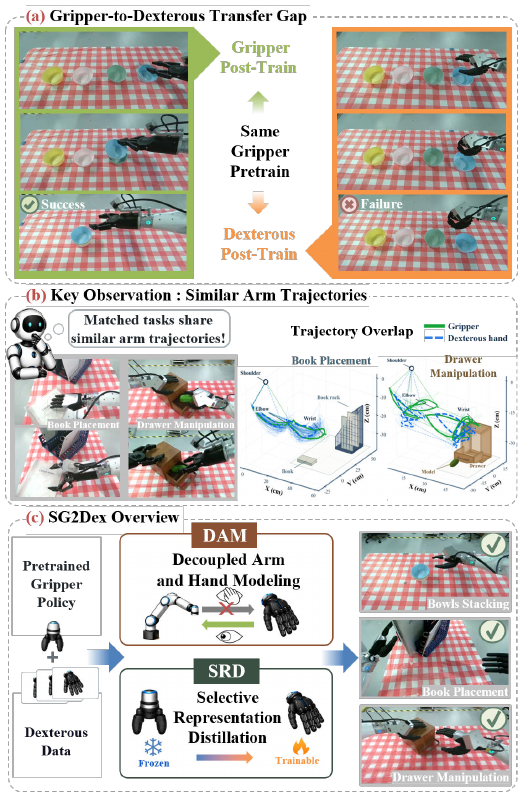}
    \caption{\textbf{Motivation and overview of SG2Dex.} Direct fine-tuning of a gripper pretrained policy suffers from a substantial embodiment gap. SG2Dex exploits the asymmetry in action transferability through Decoupled Action Modeling (DAM) and balances pretrained knowledge and dexterous-specific representation adaptation through Selective Representation Distillation (SRD)}
    \label{fig:teaser}
    \vspace{-15pt}
\end{figure}

\section{INTRODUCTION}
\label{sec:intro}
Recent progress in general-purpose robotic manipulation has been driven largely by the scaling of real-world demonstration data.
For robots equipped with parallel-grippers, available datasets have grown from hundreds of thousands to over one million trajectories across diverse tasks and embodiments \cite{brohan2023rt1,o2024open,khazatsky2024droid}.
As a result, this growing data ecosystem has enabled increasingly large-scale policy pretraining, with recent generalist model $\pi_{0.5}$ trained on over 10K hours of multi-embodiment interaction data \cite{octo2024octo,kim2024openvla,black2024pi0,intelligence2025pi05}.
\textit{In contrast,} multi-fingered dexterous manipulation remains severely data-limited.
Existing real-world dexterous datasets typically contain only tens of thousands of trajectories and on the order of one hundred hours of interaction, substantially smaller than the data available for parallel-gripper manipulation \cite{fourier2025actionnet,zhang2026dexora}.
Furthermore, dexterous hands vary considerably in their kinematics, degrees of freedom, and actuation mechanisms, making demonstrations collected from different embodiments difficult to directly aggregate into a shared training corpus \cite{zhang2026unidex}.
Consequently, collecting sufficient dexterous data to train a general manipulation policy from scratch remains difficult.
Taken together, these challenges motivate an alternative to scaling dexterous data alone: can we instead reuse the manipulation knowledge already learned from large-scale parallel-gripper data?

To answer this question, \textbf{first,} we investigate which components of manipulation behavior are transferable across embodiments, \emph{e.g., from parallel grippers to dexterous hands}.
Specifically, as shown in Fig.~\ref{fig:teaser}(b), arm trajectories from parallel-gripper and dexterous-hand demonstrations exhibit substantial overlap across matched tasks despite differences in end-effector control.
This reveals an asymmetric transfer pattern: arm motion is largely task-driven and thus more transferable across end-effectors, whereas dexterous hand control depends more strongly on embodiment-specific kinematics and high-DoF coordination \cite{chen2024object}.
However, existing vision-language-action (VLA) based dexterous hand policies~\cite{wen2025dexvla,zhong2025dexgraspvla} typically model arm and end-effector commands within a shared action representation, coupling two components with substantially different transfer and adaptation requirements.

\textbf{Second}, we find that end-effector replacement also introduces a representation-level challenge. In modern VLA policies, action generation is conditioned on shared multimodal representations integrating visual observations, language instructions, and task context. End-to-end dexterous post-training therefore updates not only the action predictor but also these shared representations. Such updates are necessary to ground task semantics, spatial relationships, and interaction cues into dexterous-specific behaviors, yet the same representations also encode transferable manipulation knowledge acquired from large-scale pretraining. Excessive adaptation may disrupt this reusable knowledge, while overly constraining or freezing the pretrained backbone can hinder the representation changes required for dexterous control \cite{driess2026knowledge,huang2026maps}. This creates a representation-level trade-off between preserving transferable knowledge and enabling sufficient adaptation to the new embodiment.

To address these challenges, in Fig.~\ref{fig:teaser}(c), we introduce \textbf{SG2Dex} (\textbf{S}elective \textbf{G}ripper-to-\textbf{Dex}terous Transfer), a cross-embodiment post-training framework that adapts pretrained parallel-gripper policies to dexterous manipulation at two complementary levels.

At the action level, we propose \textbf{Decoupled Action Modeling (DAM)}, which explicitly separates arm and hand actions into two representation streams to accommodate their distinct transfer characteristics. 
Specifically, we introduce an asymmetric cross-component attention mechanism that allows hand representations to condition on transferable arm context for coordinated manipulation, while preventing newly adapted hand representations from feeding back into the arm stream and unnecessarily perturbing pretrained arm priors. 
Notably, DAM decouples arm and hand adaptation while preserving their step-wise temporal correspondence, thereby aligning the action modeling structure with their asymmetric transferability.

At the feature representation level, we further propose \textbf{Selective Representation Distillation (SRD)}
to balance the aforementioned trade-off.
Instead of either freezing the pretrained representations or leaving them entirely unconstrained, SRD introduces a selective feature-level regularization during post-training. Moreover, rather than enforcing strict feature matching which may overly restrict embodiment-specific representation changes, SRD adopts a softer alignment objective that preserves the structural consistency of pretrained features while allowing their representations to reorganize for dexterous control. In this way, SRD balances the representation-level trade-off between retaining transferable multimodal knowledge and acquiring embodiment-specific perception grounding.

In real-world experiments across two robot embodiments and seven manipulation tasks, SG2Dex consistently outperforms all evaluated baselines, especially on multi-stage tasks.
These results highlight that SG2Dex is able to preserve transferable manipulation knowledge while effectively adapting the action and representation components required for dexterous control.

We summarize our contributions as follows:
\begin{itemize}
\item We identify two challenges in gripper-to-dexterous post-training at complementary levels: asymmetric transferability between arm and hand control at the action level, and the need to preserve reusable pretrained knowledge while adapting representations at the feature level.
\item We propose SG2Dex to address these challenges at both levels, combining Decoupled Action Modeling (DAM) for selective action adaptation with Selective Representation Distillation (SRD) for selective representation preservation and adaptation.
\item We validate SG2Dex on two real-world robot embodiments across seven manipulation tasks, consistently outperforming competing baselines,
with particularly strong gains on tasks requiring multi-stage execution.
\end{itemize}

\section{Related Work}
\subsection{Parallel-gripper manipulation models}
Manipulation foundation models are primarily driven by scaling real-world data and adapting pretrained vision-language models~\cite{brohan2023rt1,zitkovich2023rt2,kim2024openvla,octo2024octo}, achieving good performance on diverse manipulation tasks. To improve expressivity for continuous action generation, recent models further adopt dedicated generative action experts, instantiated with diffusion~\cite{liu2024rdt,wen2025dexvla}, flow matching~\cite{black2024pi0}, or discrete action tokenization~\cite{pertsch2025fast,intelligence2025pi05}. However, the pretraining data of these models is dominated by 1-DoF parallel-gripper embodiments. Directly post-training such models on small-scale dexterous-hand data often fails to exploit the pretrained manipulation knowledge, resulting in limited performance on dexterous tasks.

\subsection{Dexterous manipulation policies}
Dexterous manipulation policies have been extensively explored. Some works learn dexterous manipulation from scratch on dexterous robot data, obtained either from large-scale
simulation~\cite{wan2023unidexgrasppp,ye2025dex1b}
or from teleoperation on real hardware~\cite{cui2025shared,zhong2025dexgraspvla}. To reduce the cost of collecting dexterous robot data, others instead learn from human hand data, either by retargeting captured human hand motion to robot hands~\cite{qin2022dexmv,li2024okami,chen2024object,li2025maniptrans,tao2025dexwild}, or by directly using human videos for pretraining  ~\cite{luo2025beingh0,luo2026beingh05}.
However, reusing the manipulation priors already captured by parallel-gripper foundation models remains largely unexplored. In this work, we transfer a pretrained parallel-gripper policy to dexterous manipulation while preserving its pretrained priors.

\subsection{Cross-embodiment strategies}
Transferring manipulation skills across different robot embodiments has been widely studied. Demonstration editing serves as a basic strategy, which re-renders source demonstrations to match the target embodiment~\cite{chen2024mirage,chen2024roviaug}. However, it typically assumes comparable action spaces and cannot handle end-effectors with different dimensionality. To address this, other methods map heterogeneous embodiments into a shared space, either by aligning states, actions, or skills in a learned latent space~\cite{xu2023xskill,wang2024latent,bu2025univla},
or by designing a canonical action space grounded in kinematics~\cite{xiang2026uhas,chi2024umi,xu2025dexumi}. Nevertheless, these methods still rely on additional alignment stages or hand-crafted interfaces, together with sufficient target-embodiment data. In contrast, feature distillation transfers pretrained motion priors into the target policy through latent-space supervision~\cite{jing2026actionpriors}, preserving pretrained knowledge without paired cross-embodiment data or a hand-designed shared space, which is particularly valuable when target-embodiment data is scarce. Based on this, we adopt this strategy in SG2Dex.
\section{Method}

\begin{figure*}
    \centering
    \includegraphics[width=\textwidth]{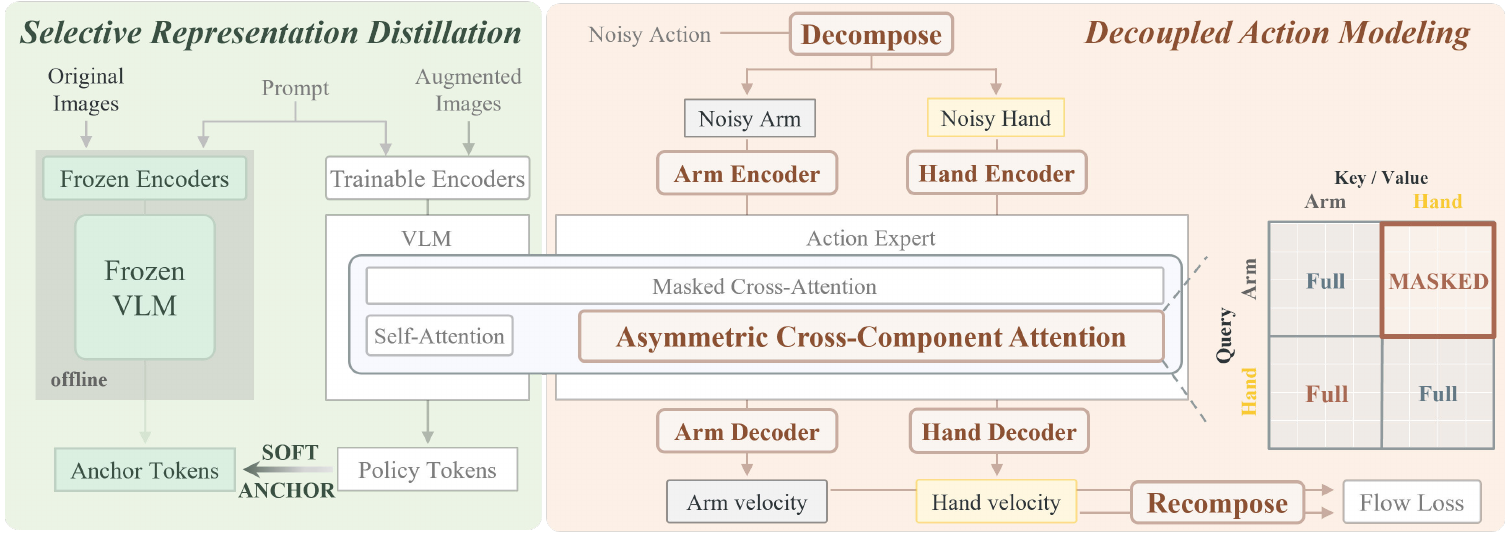}
    \caption{\textbf{Overview of SG2Dex.} SG2Dex performs selective gripper-to-dexterous-hand adaptation at two complementary levels. \textbf{Left:} Selective Representation Distillation (SRD) softly anchors selected representations of the trainable policy to features extracted by a frozen pretrained VLM, preserving reusable multimodal knowledge while allowing dexterous-specific adaptation. \textbf{Right:} Decoupled Action Modeling (DAM) decomposes actions into temporally aligned arm and hand streams with separate encoders and decoders. Within the Action Expert, asymmetric cross-embodiment attention allows hand tokens to attend to transferable arm context, while masking the reverse hand-to-arm interaction to protect pretrained arm-motion priors. The predicted arm and hand velocities are finally recomposed and optimized with the original flow-matching objective.}
    \label{fig:method}
    \vspace{-10pt}
\end{figure*}

\subsection{Preliminaries and Method Overview}
\textbf{\textit{Preliminaries.}} SG2Dex is designed as a general framework that is compatible with a broad range of VLA architectures. For the specific instantiation described below and evaluated in Sec.~\ref{sec:exp}, we adopt $\pi_{0.5}$~\cite{intelligence2025pi05} as the base model.
$\pi_{0.5}$ couples a pretrained PaliGemma vision-language model~\cite{beyer2024paligemma} with a depth-aligned action expert, where the two modules contain the same number of Transformer layers and interact through layer-wise masked cross-attention. The action stream attends to the multimodal VLM prefix, whereas the prefix representations are not conditioned on the noisy action tokens. The model is pretrained on more than 10K hours of parallel-gripper interaction data.

\textbf{\textit{SG2Dex Overview.}} Given a VLA policy pretrained predominantly on parallel-gripper data, SG2Dex adapts it to dexterous manipulation at two complementary levels, as illustrated in Fig.~\ref{fig:method}. At the action level, Decoupled Action Modeling (DAM, Sec.~\ref{subsec:dam}) accounts for the asymmetric transferability of arm and hand control by separating their action representations and introducing asymmetric information flow between them. At the feature representation level, Selective Representation Distillation (SRD, Sec.~\ref{subsec:SRD}) selectively anchors pretrained multimodal representations, preserving reusable knowledge while allowing sufficient adaptation to the new dexterous embodiment. Together, the two components enable selective cross-embodiment adaptation without unnecessarily remodeling the transferable parts of the pretrained policy.

\subsection{Decoupled Action Modeling}
\label{subsec:dam}

\textbf{\textit{Motivation.}} As discussed in Sec.~\ref{sec:intro}, gripper-to-dexterous adaptation exhibits asymmetric transferability across action components: arm motion retains substantial reusable priors from gripper pretraining, whereas dexterous hand control requires considerably stronger embodiment-specific adaptation. Modeling both components within a unified action representation therefore couples two action spaces with different adaptation requirements, allowing large updates to the hand representation to unnecessarily perturb transferable arm-motion priors.

To address this issue, we propose \textbf{Decoupled Action Modeling (DAM)} which comprises two components.

\subsubsection{Transfer-aware Action Decomposition}
\label{subsubsec:Transfer-aware Action Decomposition}
In this part, we present a transfer-aware action decomposition with temporally aligned positional encoding to decouple arm and hand action representations while maintaining temporal alignment and compatibility with the pretrained Action Expert.

To start with, the original VLA architecture maps each noisy robot action vector into a unified latent representation
\begin{equation}
z_t^{\sigma} = f_{\theta}(a_t^{\sigma}),
\end{equation}
where $a_t^{\sigma}$ denotes the noisy robot action at the $t$-th position of an action chunk with horizon $h$ at flow timestep $\sigma$, and $t\in\{1,\ldots,h\}$ indexes the temporal order within the chunk.
This formulation treats arm and hand actions as a homogeneous action space despite their different transfer characteristics. We therefore factorize the action tokenizer into two independent embedding functions:
\begin{align}
z_t^{arm,\sigma}
&= f_{\theta_{arm}}(a_t^{arm,\sigma}) \in \mathbb{R}^{d}, \\
z_t^{hand,\sigma}
&= f_{\theta_{hand}}(a_t^{hand,\sigma}) \in \mathbb{R}^{d},
\end{align}
where $a_t^{arm,\sigma}$ and $a_t^{hand,\sigma}$ denote the arm and hand components of the noisy action, respectively, and $d$ is the hidden dimension of each action token. The action decoder is factorized accordingly into separate projection heads for arm and hand commands.
For an action horizon of $h$, the resulting embeddings are organized into two component-wise streams:
\begin{equation}
\begin{aligned}
\mathcal{Z}^{\sigma}
&=
[\mathcal{Z}^{arm,\sigma};\mathcal{Z}^{hand,\sigma}] \\
&=
[z_1^{arm,\sigma},\ldots,z_h^{arm,\sigma},
z_1^{hand,\sigma},\ldots,z_h^{hand,\sigma}],
\end{aligned}
\end{equation}
where $\mathcal{Z}^{\sigma}\in\mathbb{R}^{2h\times d}$.
This organization explicitly separates the two components while preserving the input dimensionality expected by each Transformer block, allowing the pretrained blocks to be reused without modification.

Since the token sequence is grouped by action component rather than execution order, its sequence indices no longer directly encode temporal correspondence.
We therefore retain the original RoPE mechanism and assign RoPE positions as $p_i=i\bmod h$ for
$i\in\{0,\ldots,2h-1\}$, so arm and hand tokens at the
same timestep share a positional index.
where $i$ denotes the zero-indexed position of a token in the concatenated action sequence, and $p_i$ denotes the RoPE position index assigned to that token. Consequently, arm and hand tokens corresponding to the same execution timestep share the same RoPE position.

Together, this decomposition allows arm and hand representations to adapt with greater independence while preserving their temporal correspondence.

\subsubsection{Asymmetric Cross-component Attention Mechanism}
\label{subsubsec:Asymmetric Cross-component Attention Mechanism}
In the above part, we organize arm and hand actions into two separate streams, which are subsequently processed by the Transformer blocks of the Action Expert (AE). 
This raises the question of how to model their interaction while preserving their distinct transfer characteristics.
Within each stream, temporal self-attention is retained to preserve the intra-component dependencies learned by the pretrained AE. 
In contrast, cross-component interaction requires selective regulation since the arm stream inherits transferable manipulation priors from pretraining, whereas the dexterous hand stream undergoes substantial adaptation from limited demonstrations.
Unrestricted bidirectional interaction may therefore allow the shifted dexterous hand representation to perturb the pretrained arm features.

To preserve transferable arm priors while enabling coordinated manipulation, we introduce an asymmetric cross-component attention mechanism. Specifically, masked self-attention is formulated as 
\begin{equation}
\operatorname{Attn}_{\mathcal{M}}(Q,K,V)
=
\operatorname{Softmax}\!\left(
\frac{QK^{\top}}{\sqrt{d_k}}
+
\mathcal{M}
\right)V,
\end{equation}
where $d_k$ denotes the dimension of each attention head and \(Q\), \(K\), and \(V\) are obtained from linear projections of the component-wise action token sequence \(\mathcal{Z}^{\sigma}\).
Given
$\mathcal{Z}^{\sigma}=[\mathcal{Z}^{arm,{\sigma}};\mathcal{Z}^{hand,{\sigma}}]$,
we define mask $\mathcal{M}$ as the asymmetric attention mask:
\begin{equation}
\mathcal{M}
=
\begin{bmatrix}
\mathbf{0} & -\infty \\
\mathbf{0} & \mathbf{0}
\end{bmatrix},
\end{equation}
where rows correspond to query tokens and columns to key/value tokens. The diagonal blocks preserve temporal attention within each stream. The upper-right block prevents arm queries from attending to hand tokens, blocking information flow from the adapted hand stream to the pretrained arm stream. In contrast, hand queries can attend to both streams, allowing hand prediction to leverage arm context for coordinated manipulation.
This asymmetric information flow reduces direct interference from embodiment-specific hand representations to the transferable arm stream while allowing embodiment-specific hand representations to condition on transferable arm context.
Note that we retain the original attention pattern in which action queries attend to VLM tokens, and modify only the action-to-action attention mask.

\subsection{Selective Representation Distillation}
\label{subsec:SRD}
\textbf{\textit{Motivation.}} In Sec.~\ref{subsec:dam}, we disentangle arm and end-effector actions to enable transfer-aware adaptation. However, full-policy fine-tuning also updates the pretrained VLM representations through gradients from action prediction, coupling action-space adaptation with representation adaptation.
This coupling becomes particularly problematic in dexterous transfer, where the policy must adapt to substantial embodiment-specific visual changes from limited demonstrations while retaining reusable pretrained knowledge. This raises a complementary question to Decoupled Action Modeling: how should representation adaptation be regulated during dexterous fine-tuning?
To address this issue, we propose \textbf{Selective Representation Distillation} (SRD) to preserve transferable structure while retaining flexibility for embodiment-specific adaptation.

\subsubsection{Anchor Construction}
Directly freezing the VLM backbone would preserve pretrained representations but restrict adaptation to informative dexterous-specific cues such as hand pose and contact states. We instead use the frozen pretrained $\pi_{0.5}$ as a soft representational anchor.

For an observation $o$ and its corresponding language instruction $c$, the anchor receives the original observation and language pair $(o,c)$, while the trainable policy receives the same language instruction together with a stochastically augmented observation $\tilde{o}=\mathcal{A}(o)$. Their intermediate prefix representations are given by
\begin{equation}
H_{\mathrm{anchor}}^{l}(o,c)
=
F_{\theta_0}^{l}(o,c),
\quad
H_{\mathrm{policy}}^{l}(\tilde{o},c)
=
F_{\theta}^{l}(\tilde{o},c),
\end{equation}
where $\theta_0$ and $\theta$ denote the frozen pretrained and trainable policy parameters, respectively, $\mathcal{A}$ denotes a stochastic visual augmentation, and $l$ indexes the layer selected for representation anchoring. This asymmetric input design provides a stable multimodal reference from the original observation--language pair while encouraging the adapted policy to remain robust to visual perturbations.

\subsubsection{Loss Function Design}
\label{subsub:loss}
However, the anchor is not assumed to be optimal for the new dexterous embodiment. Instead, it provides a reference for transferable pretrained structure, while the trainable policy remains free to deviate when embodiment-specific adaptation is necessary. Therefore, direct Euclidean matching would additionally constrain feature scale, which may naturally change as the network adapts to the new embodiment. We therefore adopt the distillation objective using cosine similarity:
\begin{equation}
\mathcal{L}_{\mathrm{SRD}}^{l}
=
\frac{1}{N_l}
\sum_{i=1}^{N_l}
\left(
1 -
\frac{
(H_{\mathrm{policy},i}^{l})^\top H_{\mathrm{anchor},i}^{l}
}{
\lVert H_{\mathrm{policy},i}^{l} \rVert_2
\lVert H_{\mathrm{anchor},i}^{l} \rVert_2 + \epsilon
}
\right)\rlap{,}
\label{eq:SRD}
\end{equation}
where $N_l$ denotes the number of prefix tokens selected for distillation, $H_{\mathrm{policy},i}^{l}$ and $H_{\mathrm{anchor},i}^{l}$ are the corresponding policy and anchor token representations, and $\epsilon$ is a small constant for numerical stability. This objective preserves the directional structure of pretrained representations while allowing their magnitude to adapt.

\subsubsection{Selective Layer Anchoring}
\label{subsub:srd_layer}
Given the anchor construction and distillation objective, we next examine where the representational constraint should be imposed.

Anchoring at a deeper layer propagates the distillation signal through a larger portion of the VLM backbone, thereby restricting adaptation over a broader set of representations. In contrast, shallower anchoring preserves early pretrained structure while leaving later layers greater freedom to reorganize for dexterous control. The anchoring depth therefore provides a direct mechanism for balancing preservation and adaptation.
A shallow anchor can still provide an informative pretrained reference in a Transformer backbone, as Vision Transformers integrate global information from relatively early layers and exhibit less strictly hierarchical representations than convolutional networks~\cite{raghu2021vision}.
Moreover, shallow and intermediate representations in multimodal models retain fine-grained spatial information useful for localization and positional reasoning~\cite{chen2025multimodal}, which is particularly relevant to hand--object geometry and contact reasoning. We therefore favor earlier anchors while leaving deeper layers more flexible for dexterous-specific adaptation, which are verified by experiments in Sec.~\ref{subsub:repa}.
Although earlier anchoring is preferable in our setting, SRD naturally supports selective anchoring across multiple VLM depth levels:
\begin{equation}
\mathcal{L}_{\mathrm{SRD}}
=
\sum_{l \in \mathcal{S}}
\alpha_l \mathcal{L}_{\mathrm{SRD}}^{l},
\quad
\sum_{l \in \mathcal{S}} \alpha_l = 1,
\label{eq:sSRD}
\end{equation}
where $\mathcal{S}$ denotes the set of anchored layers and $\alpha_l$ controls the contribution of each layer. By selecting $\mathcal{S}$ and $\alpha_l$, SRD selectively preserves pretrained representations at different depths without uniformly constraining the entire backbone.

Overall, SRD stabilizes transferable pretrained structure while preserving sufficient flexibility for deeper representations to adapt to the visual and control requirements of the new dexterous embodiment.

\subsection{Training Objective and Implementation}

\subsubsection{Overall Training Objective}
The model is trained with a mixed objective as:
\begin{equation}
\mathcal{L} = \mathcal{L}_{\mathrm{flow}} + w_{\mathrm{SRD}} \cdot \mathcal{L}_{\mathrm{SRD}}
\end{equation}
where $\mathcal{L}_{\mathrm{flow}}$ denotes the original flow-matching loss, $\mathcal{L}_{\mathrm{SRD}}$ denotes the total distillation loss defined in Eq.~\ref{eq:sSRD}, and $w_{\mathrm{SRD}}$ globally controls the strength of representation regularization relative to the flow-matching objective.
We apply the same warmup schedule as used for the overall policy optimization. During the warmup period, we disable the SRD objective and optimize the policy using only $\mathcal{L}_{\mathrm{flow}}$. After warmup, the SRD loss is activated with $w_{\mathrm{SRD}}=0.01$.
In our experiments, we apply SRD to all VLM tokens at the $3^{rd}$ layer of the 18-layer VLM backbone.

\subsubsection{Offline Anchor Feature Caching}
To avoid an additional forward pass through the frozen anchor during each training iteration, we precompute the anchor representation used by SRD and cache it together with the corresponding training sample.
During fine-tuning, the cached representation is directly retrieved as the fixed distillation target, while only the trainable policy performs a forward pass.
Moreover, the frozen anchor is used only during training and is discarded thereafter, so SRD incurs no additional computation or model components at inference time.

\begin{table*}[t]
\centering
\caption{
Real-robot task performance over 15 trials for each method and task.
Each entry reports the mean stage-based completion score across trials following the evaluation protocol in Sec.~\ref{subsec:exp_setup}.
Bold and underlined values indicate the best and second-best results, respectively.
}
\vspace{-5pt}
\label{tab:main_results}
\begin{adjustbox}{max width=\textwidth}
\begin{tabular}{lccccccccc}
\toprule
\multicolumn{1}{c}{\multirow{2}{*}{Method}}& \multicolumn{5}{c}{GO-1 + Inspire Hand}
& \multirow{2}{*}{Avg.}
& \multicolumn{2}{c}{Franka + LEAP Hand}
& \multirow{2}{*}{Avg.} \\
\cmidrule(lr){2-6}
\cmidrule(lr){8-9}
& Drawer
& Bowl
& Tissue
& Book
& Board
&
& Plush Toy
& Flower
& \\
\midrule

\refstepcounter{mainresult}\label{row:dexgrasp}
\themainresult. DexGraspVLA~\cite{zhong2025dexgraspvla}
& 0.3
& 0.47
& 0.36
& 0.23
& \underline{0.34}
& 0.34
& --
& --
& -- \\

\refstepcounter{mainresult}\label{row:being}
\themainresult. Being-H0.5~\cite{luo2026beingh05}
& \underline{0.62}
& 0.42
& 0.40
& 0.3
& 0.31
& 0.41
& 0.73
& \underline{0.56}
& \underline{0.65} \\

\refstepcounter{mainresult}\label{row:pi05}
\themainresult. $\pi_{0.5}$ Direct Post-training~\cite{intelligence2025pi05}
& 0.28
& 0.38
& 0.36
& 0.18
& 0.04
& 0.25
& 0.45
& 0.12
& 0.29 \\

\refstepcounter{mainresult}\label{row:sg2dex}
\themainresult. \textbf{SG2Dex (Ours)}
& \textbf{0.66}
& \textbf{0.69}
& \textbf{0.56}
& \textbf{0.72}
& \textbf{0.50}
& \textbf{0.63}
& \textbf{0.88}
& \textbf{0.67}
& \textbf{0.78} \\

\addlinespace[2.5pt]
\hdashline
\addlinespace[2.5pt]

\refstepcounter{mainresult}\label{row:dam_only}
\themainresult. DAM-only (Sec.~\ref{subsec:dam})
        & 0.59
        & \underline{0.63}
        & \underline{0.50}
        & \underline{0.42}
        & 0.19
        & \underline{0.47}
        & \underline{0.83}
        & 0.36
        & 0.60 \\

\bottomrule
\end{tabular}
\end{adjustbox}
\end{table*}

\begin{figure*}[]
    \centering
    \includegraphics[width=\textwidth]{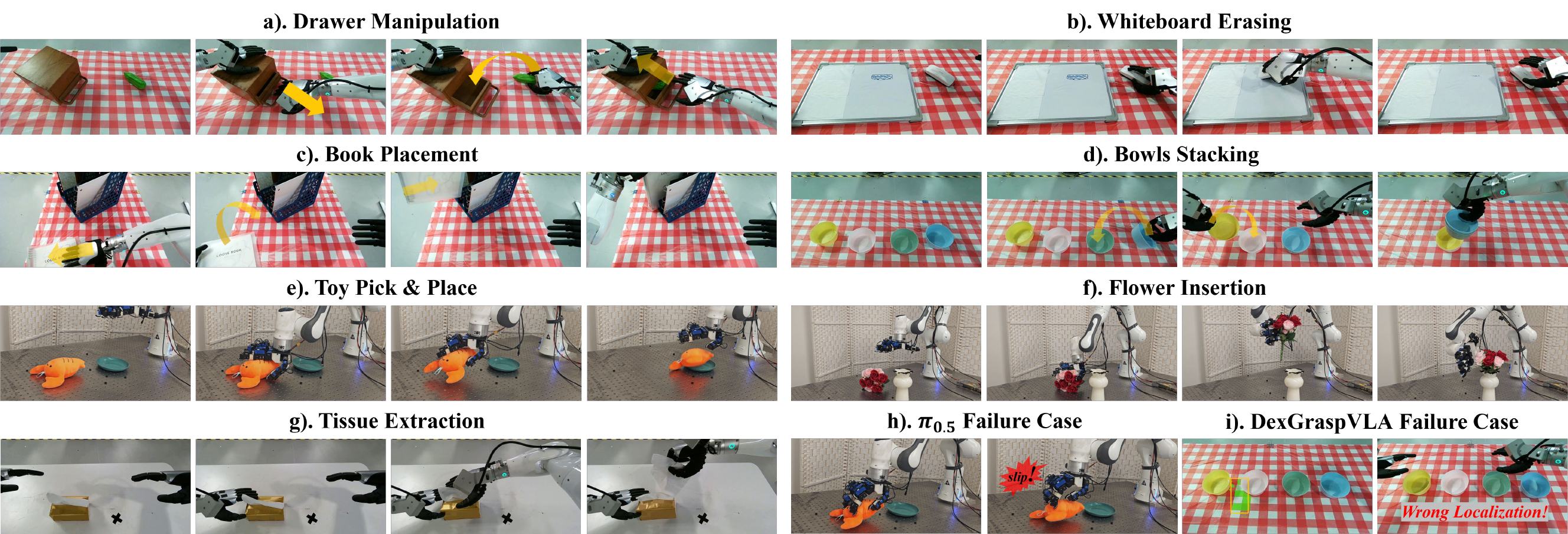}
    \caption{\textbf{Qualitative results of real-world manipulation experiments.} Representative execution sequences of different manipulation tasks are shown in chronological order from left to right. The bottom row additionally presents representative failure cases of the baseline methods.
    }
    \label{fig:exp}
    \vspace{-10pt}
\end{figure*}

\section{Experiments}
\label{sec:exp}
\subsection{Experiment Setup}
\label{subsec:exp_setup}
\subsubsection{Hardware}
We evaluate SG2Dex on two real-world platforms. The AgiBot Genie Operator-1 (GO-1) comprises dual 7-DoF arms with 6-DoF Inspire hands and is teleoperated via PICO VR. The Franka--LEAP setup combines a 7-DoF Franka Emika Panda arm with a 16-DoF LEAP hand~\cite{shaw2023leap}. The arm is controlled using a 3Dconnexion SpaceMouse, while hand motion is generated via XRobotToolkit-based human-hand retargeting~\cite{zhao2025xrobotoolkit}. 

\subsubsection{Evaluation Protocol and Grading Criteria}
For each task, we construct 15 different evaluation configurations for each model.
All models were evaluated under exactly the same 15 configurations, while the testing order within each configuration was randomly shuffled and concealed from the tester to reduce ordering bias.
Following $\pi_{0.5}$, we report the average stage-based score across the 15 trials. 
Specifically, each trial receives a score according to the furthest stage of the task successfully completed, and these scores are then averaged over all trials. 
This metric captures partial task completion and is therefore more informative than binary success for multi-step tasks.

\subsection{Tasks}
\label{subsec:tasks}
We evaluate SG2Dex on five tasks with GO-1 and two single-arm tasks with Franka--LEAP, where the single-arm setting still requires high-DoF dexterous hand control.
For GO-1, \textbf{Drawer Manipulation} requires the robot to stabilize the drawer with its left hand, open it with the right hand, place an object inside, and close the drawer. In \textbf{Bowls Stacking}, it forms two bowl stacks using both hands and then combines them into a single stack. In \textbf{Tissue Extraction}, it pulls a tissue from the deformable box. In \textbf{Book Placement}, it pushes a book toward the table edge, grasps the overhanging portion with the left hand, and places the book vertically into a holder. In \textbf{Whiteboard Erasing}, it picks up an eraser, erases the markings, and returns it to its original position.
For Franka--LEAP, \textbf{Plush Toy Pick-and-Place} requires grasping a deformable toy and placing it on the plate, while \textbf{Flower Insertion} requires grasping a bunch of artificial flowers and inserting it into a designated container.
Representative real-world execution sequences for these tasks are shown in Fig.~\ref{fig:exp}, together with some typical failure cases of the baselines.

\subsection{Baselines}
We compare SG2Dex against three baselines.
\textbf{$\pi_{0.5}$}~\cite{intelligence2025pi05} directly fine-tunes the same pretrained base checkpoint as SG2Dex  under the same training configuration, without introducing our dexterous adaptation strategy.
\textbf{DexGraspVLA}~\cite{zhong2025dexgraspvla} adopts a hierarchical architecture with a pretrained VLM for high-level vision-language grounding and planning, and a diffusion policy for low-level dexterous control. To adapt its original single-arm formulation to our embodiment, we extend the controller to jointly predict bimanual arm-hand actions.
\textbf{Being-H0.5}~\cite{luo2026beingh05} is a cross-embodiment VLA pretrained on large-scale human and robot data, using a unified action space to transfer manipulation knowledge across diverse embodiments, including dexterous hands. This makes it a particularly relevant baseline for evaluating cross-embodiment transfer in dexterous manipulation.

\subsection{Results}
\subsubsection{Overview}
We compare SG2Dex with baseline methods in Row.~\ref{row:dexgrasp}-~\ref{row:sg2dex} of Table~\ref{tab:main_results}.
Given the higher-DoF LEAP hand used in the Franka setup, we adopt Being-H0.5 as the only external baseline, as it shows stronger performance than DexGraspVLA on GO-1.
Overall, SG2Dex consistently outperforms all three baselines across the evaluated tasks.

Compared with direct $\pi_{0.5}$ post-training, SG2Dex achieves, on average, \textbf{more than 2.5$\times$} the score across all tasks.
Since both methods use the same pretrained checkpoint and are optimized under the same training schedule, the consistent performance gap shows that SG2Dex provides a more effective adaptation strategy than direct post-training across different dexterous embodiments.

SG2Dex also compares favorably with the two external baselines, which represent complementary approaches to dexterous generalization. Compared with DexGraspVLA, SG2Dex achieves an average absolute gain of 0.29 on the shared tasks, showing that fully exploiting the pretrained knowledge can be more effective than relying on a dexterous-specific hierarchical architecture.
Moreover, SG2Dex is also competitive with Being-H0.5, matching its performance on Drawer Manipulation while improving Bowls Stacking (0.42 $\rightarrow$ 0.69) and Tissue Extraction (0.40 $\rightarrow$ 0.56), and even achieving performance gains on two high-DoF dexterous-hand tasks.
Given that Being-H0.5 relies on large-scale human and multi-embodiment pretraining, these results suggest that transferring manipulation priors from a parallel-gripper pretrained VLA can enable strong dexterous generalization with substantially less adaptation data.

\subsubsection{Failure Case Analysis}
We visualize two typical failure cases of the baselines in the right bottom row of Fig.~\ref{fig:exp}. In h)., direct post-training of $\pi_{0.5}$ shows poor arm--hand coordination, where the hand closes before the arm reaches a proper grasp pose, resulting in a failed grasp above the object. In i)., DexGraspVLA mislocalizes the grasp target due to an inaccurate planner-generated object mask (overlaid in green and highlighted by the yellow bounding box in the left image), causing the low-level policy to grasp at an incorrect location.
In contrast, our method addresses both issues within an end-to-end policy by decoupling arm--hand adaptation without relying on a separate high-level planner.

\subsection{Ablation Study}
\label{subsec:ablations}
We conduct ablation studies on a representative subset of long-horizontal tasks to examine SG2Dex from three aspects:
(1) How much do DAM (Sec.~\ref{subsec:dam}) and SRD (Sec.~\ref{subsec:SRD}) each contribute?
(2) Is asymmetric cross-component attention necessary?
(3) How do the anchor layer and distillation objective affect SRD?

\subsubsection{Component contribution}
Row-~\ref{row:dam_only} of Table~\ref{tab:main_results} presents the component ablation results of our method. Compared to directly fine-tuning $\pi_{0.5}$ (Row-~\ref{row:pi05}), introducing
DAM improves the average scoring rate from 0.26 to 0.50, with consistent gains across all tasks, indicating that separating arm and hand adaptation provides a more effective action representation for dexterous post-training. In Row-~\ref{row:sg2dex}, adding SRD on top of DAM further increases the average score to 0.67. The gain is especially pronounced on Book Placement (0.42 $\rightarrow$ 0.72) and Whiteboard Erasing (0.19 $\rightarrow$ 0.50), suggesting that representation regularization complements action-level adaptation on more challenging tasks.
Overall, combining DAM and SRD improves the absolute score by 0.41 over direct post-training.

\subsubsection{Attention design}
\begin{table}[!t]
\centering
\caption{Ablation of cross-component attention variants on Drawer Manipulation, Bowl Stacking, and Tissue Extraction.}
\vspace{-5pt}
\label{tab:ablation_attention}

\fontsize{8.5pt}{10pt}\selectfont
\renewcommand{\arraystretch}{1.05}

\begin{tabular*}{0.88\columnwidth}{
    @{\extracolsep{\fill}} lccc @{}
}
\toprule
Attention Variant & Drawer & Bowl & Tissue \\
\midrule
Bidirectional & 0.25 & 0.08 & 0.10 \\
Asymmetric    & 0.59 & 0.63 & 0.50 \\
\bottomrule
\end{tabular*}
\end{table}

We compare bidirectional and asymmetric cross-component attention in Table~\ref{tab:ablation_attention}.
In the asymmetric design, as detailed in Sec.~\ref{subsubsec:Asymmetric Cross-component Attention Mechanism}, hand tokens can attend to both arm and hand tokens, while arm tokens are restricted from attending to the hand tokens. The bidirectional variant removes the restriction, allowing arm tokens to attend to hand tokens.
To isolate the effect of SRD, we conduct this comparison on the DAM-only variant and change only the attention pattern while keeping all other settings fixed.
Compared with asymmetric attention, bidirectional attention reduces the average score across the three tasks by 0.43. We frequently observe that bidirectional interaction leads to arm--hand desynchronization in Drawer Manipulation and Bowl Stacking, while in Tissue Extraction the arm often fails to reach an appropriate pose when the hand closes.
This result shows that allowing the hand stream to attend to arm context while blocking the reverse interaction provides substantially more effective cross-embodiment adaptation.

\subsubsection{Representation anchoring}
\label{subsub:repa}
Table~\ref{tab:ablation_layer_loss} examines two design choices in SRD: the distillation objective (Sec.~\ref{subsub:loss}) and the anchoring depth (Sec.~\ref{subsub:srd_layer}).
We train six variants by anchoring a single VLM layer from \{3, 9, 18\} and applying either Euclidean distance or cosine similarity between the trainable policy and the frozen pretrained anchor, while keeping all other settings unchanged.
Instead of trying to identify a universally optimal layer or an exhaustive combination of multiple anchoring layers, our goal is to examine the design principles discussed in Sec.~\ref{subsub:srd_layer}.
Overall, anchoring shallower representations performs better than imposing the constraint at deeper layers. These results support preserving pretrained structure at earlier layers while leaving deeper representations more flexible for dexterous-specific adaptation. We also observe that cosine similarity generally outperforms Euclidean distance at the same anchoring layer, which is consistent with our motivation for using a softer constraint that preserves feature direction without directly restricting the magnitude.

\begin{table}[!t]
\centering
\caption{Joint ablation of the SRD anchoring layer and distillation objective
(Euc.: Euclidean Distance; Cos.: Cosine Similarity). Bold values indicate the best result for each task.}
\vspace{-5pt}
\label{tab:ablation_layer_loss}

\fontsize{8.5pt}{10pt}\selectfont

\renewcommand{\arraystretch}{1.05}

\begin{tabular*}{\columnwidth}{
@{\extracolsep{\fill}}
c
ccc
@{\hspace{14pt}}
ccc
@{}
}
\toprule

\multirow{2}{*}{\shortstack{Anchor\\Objective}}
& \multicolumn{3}{c}{Drawer}
& \multicolumn{3}{c}{Bowl} \\

\cmidrule(l{10pt}r{15pt}){2-4}
\cmidrule(lr){5-7}

& 3 & 9 & 18
& 3 & 9 & 18 \\

\midrule

Euc.
& 0.51 & 0.42 & 0.40
& 0.40 & 0.43 & 0.33 \\

\textbf{Cos.}
& \textbf{0.66} & 0.49 & 0.52
& \textbf{0.69} & 0.63 & 0.53 \\

\bottomrule
\end{tabular*}
\vspace{-10pt}
\end{table}

\section{CONCLUSION}

In this work, we address the data scarcity of dexterous manipulation by transferring large-scale parallel-gripper priors to dexterous hands. We propose SG2Dex, which combines Decoupled Action Modeling (DAM) to accommodate the asymmetric transferability of arm and hand motion with Selective Representation Distillation (SRD) to preserve reusable pretrained knowledge while enabling dexterous-specific adaptation. Experiments on two real-world robot embodiments across seven tasks show consistent improvements over direct post-training and competing baselines, particularly on multi-stage tasks.
Beyond single-embodiment adaptation, SG2Dex may also motivate a \emph{pretrain--mid-train--finetune} paradigm, where mixed dexterous data serves as an intermediate bridge between large-scale gripper pretraining and target-embodiment fine-tuning.

{

}


\begin{thebibliography}{10}
\providecommand{\url}[1]{#1}
\csname url@rmstyle\endcsname
\providecommand{\newblock}{\relax}
\providecommand{\bibinfo}[2]{#2}
\providecommand\BIBentrySTDinterwordspacing{\spaceskip=0pt\relax}
\providecommand\BIBentryALTinterwordstretchfactor{4}
\providecommand\BIBentryALTinterwordspacing{\spaceskip=\fontdimen2\font plus
\BIBentryALTinterwordstretchfactor\fontdimen3\font minus
  \fontdimen4\font\relax}
\providecommand\BIBforeignlanguage[2]{{%
\expandafter\ifx\csname l@#1\endcsname\relax
\typeout{** WARNING: IEEEtran.bst: No hyphenation pattern has been}%
\typeout{** loaded for the language `#1'. Using the pattern for}%
\typeout{** the default language instead.}%
\else
\language=\csname l@#1\endcsname
\fi
#2}}

\bibitem{brohan2023rt1}
A.~Brohan, N.~Brown, J.~Carbajal, Y.~Chebotar, J.~Dabis, C.~Finn,
  \emph{et~al.}, ``{RT-1}: Robotics transformer for real-world control at
  scale,'' in \emph{Robotics: Science and Systems (RSS)}, 2023.

\bibitem{o2024open}
A.~O’Neill, A.~Rehman, A.~Maddukuri, A.~Gupta, A.~Padalkar, A.~Lee,
  A.~Pooley, A.~Gupta, A.~Mandlekar, A.~Jain, \emph{et~al.}, ``Open
  x-embodiment: Robotic learning datasets and rt-x models: Open x-embodiment
  collaboration 0,'' in \emph{2024 IEEE International Conference on Robotics
  and Automation (ICRA)}.\hskip 1em plus 0.5em minus 0.4em\relax IEEE, 2024,
  pp. 6892--6903.

\bibitem{khazatsky2024droid}
A.~Khazatsky, K.~Pertsch, S.~Nair, A.~Balakrishna, S.~Dasari, S.~Karamcheti,
  S.~Nasiriany, M.~K. Srirama, L.~Y. Chen, K.~Ellis, \emph{et~al.}, ``Droid: A
  large-scale in-the-wild robot manipulation dataset,'' \emph{arXiv preprint
  arXiv:2403.12945}, 2024.

\bibitem{octo2024octo}
{Octo Model Team}, D.~Ghosh, H.~Walke, K.~Pertsch, K.~Black, O.~Mees,
  S.~Dasari, \emph{et~al.}, ``Octo: An open-source generalist robot policy,''
  in \emph{Robotics: Science and Systems (RSS)}, 2024.

\bibitem{kim2024openvla}
M.~J. Kim, K.~Pertsch, S.~Karamcheti, T.~Xiao, A.~Balakrishna, S.~Nair,
  \emph{et~al.}, ``{OpenVLA}: An open-source vision-language-action model,'' in
  \emph{Conference on Robot Learning (CoRL)}, 2024.

\bibitem{black2024pi0}
K.~Black, N.~Brown, D.~Driess, A.~Esmail, M.~Equi, C.~Finn, \emph{et~al.},
  ``{$\pi_0$}: A vision-language-action flow model for general robot control,''
  2024.

\bibitem{intelligence2025pi05}
{Physical Intelligence}, ``{$\pi_{0.5}$}: A vision-language-action model with
  open-world generalization,'' 2025.

\bibitem{fourier2025actionnet}
Y.~M. Fourier ActionNet~Team, ``Actionnet: A dataset for dexterous bimanual
  manipulation,'' 2025.

\bibitem{zhang2026dexora}
Z.~Zhang, J.~Pang, Z.~Yang, K.~Li, M.~Liao, S.~Zhang, G.~Chi, J.~Guo, H.-a.
  Gao, M.~Shi, \emph{et~al.}, ``Dexora: Open-source vla for high-dof bimanual
  dexterity,'' \emph{arXiv preprint arXiv:2605.18722}, 2026.

\bibitem{zhang2026unidex}
G.~Zhang, Q.~Xu, H.~Zhang, J.~Ma, L.~He, Y.~Bao, Z.~Ping, Z.~Yuan, C.~Lu,
  C.~Yuan, \emph{et~al.}, ``Unidex: A robot foundation suite for universal
  dexterous hand control from egocentric human videos,'' \emph{arXiv preprint
  arXiv:2603.22264}, 2026.

\bibitem{chen2024object}
Y.~Chen \emph{et~al.}, ``Object-centric dexterous manipulation from human
  motion data,'' 2024.

\bibitem{wen2025dexvla}
J.~Wen, Y.~Zhu, J.~Li, Z.~Tang, C.~Shen, and F.~Feng, ``{DexVLA}:
  Vision-language model with plug-in diffusion expert for general robot
  control,'' 2025.

\bibitem{zhong2025dexgraspvla}
Y.~Zhong, X.~Huang, R.~Li, C.~Zhang, Z.~Chen, T.~Guan, \emph{et~al.},
  ``{DexGraspVLA}: A vision-language-action framework towards general dexterous
  grasping,'' 2025.

\bibitem{driess2026knowledge}
D.~Driess, J.~Springenberg, B.~Ichter, L.~Yu, A.~Li-Bell, K.~Pertsch, A.~Ren,
  H.~Walke, Q.~Vuong, L.~X. Shi, \emph{et~al.}, ``Knowledge insulating
  vision-language-action models: Train fast, run fast, generalize better,''
  \emph{Advances in Neural Information Processing Systems}, vol.~38, pp.
  102\,867--102\,888, 2026.

\bibitem{huang2026maps}
C.~Huang, M.~M. Zhang, R.~Azarcon, G.~Chou, and Z.~Kira, ``Maps: Preserving
  vision-language representations via module-wise proximity scheduling for
  better vision-language-action generalization,'' in \emph{Proceedings of the
  IEEE/CVF Conference on Computer Vision and Pattern Recognition}, 2026, pp.
  32\,451--32\,462.

\bibitem{zitkovich2023rt2}
B.~Zitkovich, T.~Yu, S.~Xu, P.~Xu, T.~Xiao, F.~Xia, \emph{et~al.}, ``{RT-2}:
  Vision-language-action models transfer web knowledge to robotic control,'' in
  \emph{Conference on Robot Learning (CoRL)}, 2023.

\bibitem{liu2024rdt}
S.~Liu, L.~Wu, B.~Li, H.~Tan, G.~Chen, Z.~Wang, \emph{et~al.}, ``{RDT-1B}: A
  diffusion foundation model for bimanual manipulation,'' in
  \emph{International Conference on Learning Representations (ICLR)}, 2025.

\bibitem{pertsch2025fast}
K.~Pertsch, K.~Stachowicz, B.~Ichter, \emph{et~al.}, ``{FAST}: Efficient action
  tokenization for vision-language-action models,'' 2025.

\bibitem{wan2023unidexgrasppp}
W.~Wan, H.~Geng, Y.~Liu, Z.~Shan, Y.~Yang, L.~Yi, and H.~Wang,
  ``{UniDexGrasp++}: Improving dexterous grasping policy learning via
  geometry-aware curriculum and iterative generalist-specialist learning,'' in
  \emph{IEEE/CVF International Conference on Computer Vision (ICCV)}, 2023.

\bibitem{ye2025dex1b}
J.~Ye, K.~Wang, C.~Yuan, R.~Yang, Y.~Li, J.~Zhu, \emph{et~al.}, ``{Dex1B}:
  Learning with 1b demonstrations for dexterous manipulation,'' 2025.

\bibitem{cui2025shared}
Y.~Cui \emph{et~al.}, ``End-to-end dexterous arm-hand {VLA} policies via shared
  autonomy: {VR} teleoperation augmented by autonomous hand {VLA} policy for
  efficient data collection,'' 2025.

\bibitem{qin2022dexmv}
Y.~Qin, Y.-H. Wu, S.~Liu, H.~Jiang, R.~Yang, Y.~Fu, and X.~Wang, ``{DexMV}:
  Imitation learning for dexterous manipulation from human videos,'' in
  \emph{European Conference on Computer Vision (ECCV)}, 2022.

\bibitem{li2024okami}
J.~Li, Y.~Zhu, Y.~Xie, Z.~Jiang, M.~Seo, G.~Pavlakos, and Y.~Zhu, ``{OKAMI}:
  Teaching humanoid robots manipulation skills through single video
  imitation,'' in \emph{Conference on Robot Learning (CoRL)}, 2024.

\bibitem{li2025maniptrans}
K.~Li, P.~Li, T.~Liu, Y.~Li, and S.~Huang, ``Efficient dexterous bimanual
  manipulation transfer via residual learning,'' in \emph{IEEE/CVF Conference
  on Computer Vision and Pattern Recognition (CVPR)}, 2025.

\bibitem{tao2025dexwild}
T.~Tao, M.~K. Srirama, J.~J. Liu, K.~Shaw, and D.~Pathak, ``{DexWild}:
  Dexterous human interactions for in-the-wild robot policies,'' 2025.

\bibitem{luo2025beingh0}
H.~Luo, Y.~Feng, W.~Zhang, S.~Zheng, Y.~Wang, H.~Yuan, \emph{et~al.},
  ``Being-h0: Vision-language-action pretraining from large-scale human
  videos,'' 2025.

\bibitem{luo2026beingh05}
H.~Luo, Y.~Wang, W.~Zhang, S.~Zheng, Z.~Xi, C.~Xu, \emph{et~al.}, ``Being-h0.5:
  Scaling human-centric robot learning for cross-embodiment generalization,''
  2026.

\bibitem{chen2024mirage}
L.~Y. Chen, K.~Hari, K.~Dharmarajan, C.~Xu, Q.~Vuong, and K.~Goldberg,
  ``Mirage: Cross-embodiment zero-shot policy transfer with cross-painting,''
  2024.

\bibitem{chen2024roviaug}
L.~Y. Chen, C.~Xu, K.~Dharmarajan, M.~Z. Irshad, R.~Cheng, K.~Keutzer,
  M.~Tomizuka, Q.~Vuong, and K.~Goldberg, ``{Rovi-Aug}: Robot and viewpoint
  augmentation for cross-embodiment robot learning,'' in \emph{Conference on
  Robot Learning (CoRL)}, 2024.

\bibitem{xu2023xskill}
M.~Xu, Z.~Xu, C.~Chi, M.~Veloso, and S.~Song, ``{XSkill}: Cross embodiment
  skill discovery,'' in \emph{Conference on Robot Learning (CoRL)}, 2023.

\bibitem{wang2024latent}
T.~Wang \emph{et~al.}, ``Cross-embodiment robot manipulation skill transfer
  using latent space alignment,'' 2024.

\bibitem{bu2025univla}
Q.~Bu \emph{et~al.}, ``{UniVLA}: Learning to act anywhere with task-centric
  latent actions,'' 2025.

\bibitem{xiang2026uhas}
Y.~Xiang \emph{et~al.}, ``Cross-embodiment robot manipulation via a unified
  hand action space,'' 2026.

\bibitem{chi2024umi}
C.~Chi, Z.~Xu, C.~Pan, E.~Cousineau, B.~Burchfiel, S.~Feng, R.~Tedrake, and
  S.~Song, ``Universal manipulation interface: In-the-wild robot teaching
  without in-the-wild robots,'' in \emph{Robotics: Science and Systems (RSS)},
  2024.

\bibitem{xu2025dexumi}
M.~Xu, H.~Zhang, Y.~Hou, Z.~Xu, L.~Fan, M.~Veloso, and S.~Song, ``{DexUMI}:
  Using human hand as the universal manipulation interface for dexterous
  manipulation,'' in \emph{Conference on Robot Learning (CoRL)}, 2025.

\bibitem{jing2026actionpriors}
D.~Jing, T.~Zhang, J.~Liu, \emph{et~al.}, ``Learning action priors for
  cross-embodiment robot manipulation,'' 2026.

\bibitem{beyer2024paligemma}
L.~Beyer, A.~Steiner, A.~S. Pinto, A.~Kolesnikov, X.~Wang, D.~Salz, M.~Neumann,
  I.~Alabdulmohsin, M.~Tschannen, E.~Bugliarello, \emph{et~al.}, ``Paligemma: A
  versatile 3b vlm for transfer,'' \emph{arXiv preprint arXiv:2407.07726},
  2024.

\bibitem{raghu2021vision}
M.~Raghu, T.~Unterthiner, S.~Kornblith, C.~Zhang, and A.~Dosovitskiy, ``Do
  vision transformers see like convolutional neural networks?'' \emph{Advances
  in neural information processing systems}, vol.~34, pp. 12\,116--12\,128,
  2021.

\bibitem{chen2025multimodal}
H.~Chen, J.~Lin, X.~Chen, Y.~Fan, J.~Dong, X.~Jin, H.~Su, J.~Fu, and X.~Shen,
  ``Multimodal language models see better when they look shallower,'' in
  \emph{Proceedings of the 2025 Conference on Empirical Methods in Natural
  Language Processing}, 2025, pp. 6688--6706.

\bibitem{shaw2023leap}
K.~Shaw, A.~Agarwal, and D.~Pathak, ``Leap hand: Low-cost, efficient, and
  anthropomorphic hand for robot learning,'' \emph{arXiv preprint
  arXiv:2309.06440}, 2023.

\bibitem{zhao2025xrobotoolkit}
Z.~Zhao, L.~Yu, K.~Jing, and N.~Yang, ``Xrobotoolkit: A cross-platform
  framework for robot teleoperation,'' \emph{arXiv preprint arXiv:2508.00097},
  2025.

\end{thebibliography}
\end{document}